\documentclass{article}
\usepackage{microtype}
\usepackage{graphicx}
\usepackage{subcaption}
\usepackage{booktabs}
\usepackage{hyperref}

\usepackage[accepted]{icml2027}
\usepackage{amsmath,amssymb,mathtools,amsthm}
\usepackage[capitalize,noabbrev]{cleveref}
\usepackage{xcolor,colortbl}

\definecolor{TeacherBg}{HTML}{EAF0F7}
\definecolor{OursBg}{HTML}{FCEBEA}
\definecolor{OursRed}{HTML}{A32638}
\newcommand{\bestscore}[1]{\textbf{#1}}
\newcommand{\secondscore}[1]{\underline{#1}}
\newcommand{\teacherrow}{\rowcolor{TeacherBg}}
\newcommand{\oursrow}{\rowcolor{OursBg}}

\newcommand{\finding}[3]{\par\medskip\noindent\textbf{Finding #1: #2.} #3\par\medskip}

\usepackage{xcolor}
\providecommand{\beatteacher}[1]{\textcolor[HTML]{A61B29}{#1}}

\usepackage{eso-pic}
\makeatletter
\icml@noticeprintedtrue
\makeatother
\begin{document}
\twocolumn[
  \AddToShipoutPictureFG*{%
      \AtPageUpperLeft{%
        \put(50,-100){%
          \includegraphics[width=0.35\textwidth]{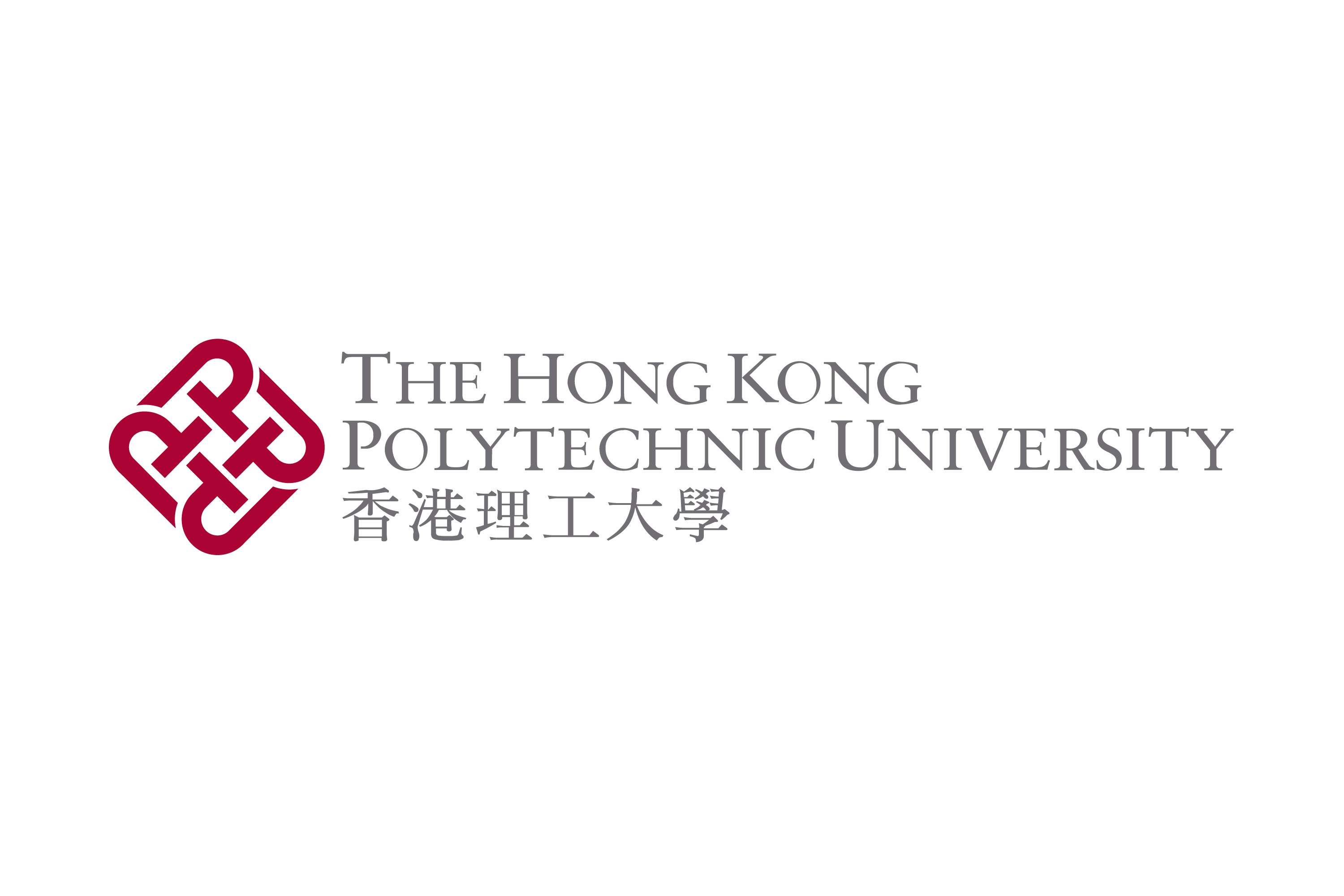}%
        }%
      }%
    }
  \icmltitle{Pretraining Generalizable Optimizers for Constrained Multi-Objective Optimization}

  {\centering
    \large\bfseries
    Weibo Gao, Xingyu Wu, Kay Chen Tan\par
  }

  \vspace{0.12in}

  {\centering
    \normalsize
    Department of Data Science and Artificial Intelligence\\
    The Hong Kong Polytechnic University, Hong Kong SAR, China\\[3pt]
    \texttt{weibo.gao@polyu.edu.hk}\par
  }

  \icmlkeywords{Constrained Multi-Objective Optimization, Learning-Based Optimization, Algorithm Modelization}
  \vskip 0.3in
]

\hypersetup{
    pdfauthor={Weibo Gao, Xingyu Wu, Kay Chen Tan},
    pdfsubject={Preprint}
}

\begin{abstract}
Pretrained optimizers have shown promise in learning reusable search strategies across black-box optimization problems. However, existing pretrained optimizers primarily address unconstrained problems, while learning-based approaches to constrained multi-objective optimization problems (CMOPs) remain largely limited to specific search mechanisms. A key challenge in learning generalizable search strategies for CMOPs is that complex interactions between objectives and constraints require dynamically balancing feasibility, convergence, and diversity across different problems and search stages. To address this challenge, we propose \textbf{UniCMO}, a pretrained \textbf{Uni}fied \textbf{C}onstrained \textbf{M}ulti-Objective \textbf{O}ptimizer that learns to generate candidate populations conditioned on current and historical search states. UniCMO learns dimension-general, constraint-aware search representations to share search knowledge across problems and exploits problem-specific population structures to translate this knowledge into adaptive search behaviors. It first learns from the complementary optimization experience of multiple evolutionary algorithms and then refines its strategies through feedback from its own search. Experiments demonstrate the generalization and dimensional scalability of UniCMO, with a single model surpassing the strongest teacher in seven of eight hypervolume ratio comparisons and achieving the highest aggregate ratios across all evaluated dimensionalities in out-of-distribution settings.
\end{abstract}

\section{Introduction}

Many scientific and engineering applications involve optimizing multiple conflicting objectives subject to complex constraints~\citep{liang2023survey}. In energy scheduling, for example, operating costs and carbon emissions need to be jointly minimized while satisfying supply--demand balance and operational constraints. Constrained multi-objective optimization problems (CMOPs) aim to find a set of feasible Pareto-optimal solutions whose objective vectors constitute the constrained Pareto front (CPF). In this work, we focus on the black-box setting, where objective and constraint functions are accessible only through function evaluations.

Existing constrained multi-objective evolutionary algorithms (CMOEAs) employ diverse search strategies to coordinate feasibility, convergence, and diversity, exhibiting complementary strengths across different objective landscapes and feasible-region structures. However, these handcrafted strategies are often tailored to particular problem characteristics, limiting their adaptability to diverse CMOPs~\citep{fan2019pps,li2019ctaea,tian2021ccmo}. Recent advances in learning-based optimization offer a promising alternative by automatically acquiring reusable search strategies~\citep{tang2024l2o,yao2026am}. Through performance-driven meta-training~\citep{lange2023les,li2024pom,han2025epom} or learning from optimization trajectories~\citep{lange2024evotf,hong2026ppm}, pretrained optimizers have demonstrated promising generalization in single- and multi-objective optimization. However, most pretrained optimizers primarily address unconstrained problems, while learning-based approaches to CMOPs largely focus on specific search mechanisms. For example, \citet{du2026metasg} learn a meta-policy to guide search region selection within a surrogate-assisted evolutionary algorithm. Pretraining a generalizable optimizer for CMOPs remains challenging because the interplay between objectives and constraints gives rise to diverse and evolving search requirements, requiring the optimizer to dynamically coordinate feasibility, convergence, and diversity across problems and search stages. This raises an important question: \textit{How can we pretrain an optimizer to acquire generalizable and scalable search capabilities for diverse CMOPs?}

Given the complementary strengths of existing CMOEAs, a natural approach, inspired by recent advances in learning from optimization trajectories~\citep{lange2024evotf,hong2026ppm}, is to reuse their search experience to learn how to evolve populations according to their search states within a unified model.
However, transforming such experience into generalizable and scalable optimization capabilities for CMOPs presents three key challenges. \textbf{First, unified search representation.} CMOPs differ in the dimensionalities and numerical scales of their decision, objective, and constraint spaces, while the search utility of each individual depends on its constraint satisfaction, Pareto relationships with other individuals, and the evolving search state. Learning transferable search strategies therefore requires a unified representation that captures individual characteristics, population interactions, and historical search dynamics. \textbf{Second, adaptive candidate generation.} Although different CMOPs may share similar search requirements, effective search directions depend on their specific population structures and decision spaces. The challenge is to translate shared search knowledge into adaptive search behaviors across different dimensionalities. \textbf{Third, effective search knowledge acquisition.} Different teacher algorithms provide complementary but potentially conflicting search experiences, while search requirements also vary across dimensionalities. Moreover, the effectiveness of learned strategies ultimately depends on their impact on subsequent population evolution, motivating selective learning from teacher experience and further refinement through actual optimization feedback.

To address these challenges, we propose \textbf{UniCMO}, a pretrained \textbf{Uni}fied \textbf{C}onstrained \textbf{M}ulti-Objective \textbf{O}ptimizer that formulates search knowledge acquisition as conditional population generation, learning to generate subsequent populations from current and historical search states. Following the general architecture of Algorithm Modelization~\citep{yao2026am}, UniCMO develops an encoder--decoder architecture tailored to the search requirements of CMOPs. Its encoder learns dimension-general, constraint-aware search representations by modeling individual characteristics, Pareto-related population interactions, and historical search dynamics, enabling search knowledge sharing across heterogeneous CMOPs. The decoder combines learnable evolutionary priors~\citep{storn1997de} with group-conditioned flow matching~\citep{lipman2023flow,tong2024improving}, exploiting problem-specific population structures to translate shared search knowledge into adaptive candidate generation. To acquire and refine effective search strategies, UniCMO adopts a two-stage training framework. The first stage integrates complementary teacher experience through family-wise teacher selection and quality-guided trajectory learning, followed by dimension-wise fine-tuning to accommodate varying search requirements. The second stage explores performance-driven policy refinement through feedback from the model's own search.
Our main contributions are summarized as follows:

\begin{itemize}
    \item We investigate optimizer pretraining for constrained multi-objective optimization, exploring how complementary search experiences from multiple evolutionary algorithms can be transformed into generalizable and scalable optimization capabilities.

    \item We propose UniCMO, which formulates search knowledge acquisition as conditional population generation. It learns dimension-general, constraint-aware search representations and exploits problem-specific population structures to translate shared search knowledge into adaptive candidate generation. A two-stage training framework combines teacher trajectory learning with performance-driven policy refinement.

    \item Extensive experiments demonstrate the generalization and dimensional scalability of UniCMO. A single model surpasses the strongest teacher in seven of eight aggregate hypervolume ratio comparisons and achieves the highest ratios across all evaluated dimensionalities in out-of-distribution settings. Analyses reveal the benefits of selective teacher learning and the dimension-dependent effectiveness of training strategies.
\end{itemize}

\section{Related Work and Background}

We first introduce black-box constrained multi-objective optimization and its search challenges, followed by a review of evolutionary algorithms and learning-based optimization methods, with particular emphasis on optimizer pretraining.

\subsection{Black-Box Constrained Multi-Objective Optimization}

Constrained multi-objective optimization problems (CMOPs) seek optimal trade-offs among conflicting objectives subject to constraints~\citep{liang2023survey}. Given a decision vector $\mathbf{x}=(x_1,\ldots,x_D)$, a continuous CMOP with $M$ objectives, $J_g$ inequality constraints, and $J_h$ equality constraints is formulated as
\begin{equation}
\begin{aligned}
\min_{\mathbf{x}\in\Omega}\quad
&\mathbf{f}(\mathbf{x})=(f_1(\mathbf{x}),\ldots,f_M(\mathbf{x})),\\
\mathrm{s.t.}\quad
&g_j(\mathbf{x})\leq 0,\quad j=1,\ldots,J_g,\\
&h_k(\mathbf{x})=0,\quad k=1,\ldots,J_h,
\end{aligned}
\label{eq:cmop}
\end{equation}
where $\Omega=\prod_{d=1}^{D}[l_d,u_d]$ denotes the decision space. In the black-box setting, objective and constraint functions are accessible only through function evaluations. Transforming equality constraints into $|h_k(\mathbf{x})|-\delta\leq 0$ with tolerance $\delta$ yields a unified constraint vector $\mathbf{c}(\mathbf{x})=(c_1(\mathbf{x}),\ldots,c_C(\mathbf{x}))$, where $C=J_g+J_h$. Constraint violation (CV) is defined as
\begin{equation}
CV(\mathbf{x})=\sum_{i=1}^{C}\max(0,c_i(\mathbf{x})),
\label{eq:cv}
\end{equation}
where $CV(\mathbf{x})=0$ indicates feasibility. A small numerical tolerance accounts for floating-point precision in feature construction. A solution Pareto-dominates another if it is no worse in all objectives and better in at least one. Feasible solutions not dominated by any other feasible solution are constrained Pareto-optimal, and their objective vectors constitute the constrained Pareto front (CPF). Constraints may reshape the Pareto front~\citep{ma2019test}, creating narrow feasible regions, infeasible barriers, and disconnected fronts~\citep{fan2020difficulty}. Complex interactions between objective and constraint landscapes~\citep{vodopija2022feature} require optimizers to dynamically balance feasibility (satisfying constraints), convergence (approaching the CPF), and diversity (covering different trade-offs) under a limited function evaluation budget $B$.

\subsection{Evolutionary Algorithms for CMOPs}

Constrained multi-objective evolutionary algorithms (CMOEAs) evolve populations through candidate generation, evaluation, and environmental selection~\citep{liang2023survey}. To coordinate feasibility, convergence, and diversity, classical constraint-handling techniques balance objective optimization and constraint satisfaction through stochastic ranking~\citep{runarsson2000stochastic}, adaptive constraint handling~\citep{woldesenbet2009constraint}, and constraint dominance~\citep{deb2002nsga2}. Subsequent studies extend this coordination to the overall search process by adjusting search priorities across optimization stages~\citep{fan2019pps} or maintaining complementary search behaviors through multi-archive collaboration and multi-population coevolution~\citep{li2019ctaea,tian2021ccmo}. Recent efforts further address the challenges posed by complex constraints and high-dimensional decision spaces~\citep{liu2025a,si2025,zhong2026}. Although these handcrafted strategies exhibit complementary strengths across different problem characteristics and dimensionalities~\citep{ma2019test,fan2020difficulty,ming2026comparison}, their effectiveness remains problem-dependent, motivating the learning of generalizable search strategies from their complementary optimization experience.

\subsection{Learning-Based Optimization Methods}

Learning-based optimization explores how to reduce reliance on handcrafted search strategies and improve generalization across optimization problems~\citep{tang2024l2o,ma2026metabbo}. Related research has addressed these goals through learning specific search mechanisms, transferring optimization knowledge, and pretraining optimizers. \textbf{Learning specific search mechanisms} reduces manual design efforts by automatically acquiring search information~\citep{ma2025neurela,seiler2025deepela,muller2023pfns4bo,yao2025fomemo} or learning search decisions~\citep{li2014,sharma2019,sun2021}. For CMOPs, learning has been employed to improve candidate generation, constraint handling, and cross-problem search control~\citep{liu2025b,peng2026,shao2026aop,yang2026rlimtcmobs,du2026metasg}, while the overall search strategy remains largely dependent on handcrafted algorithmic designs. \textbf{Optimization knowledge transfer} improves adaptability by reusing knowledge from previously solved problems~\citep{tan2021transfer,wang2026transfer}, but its effectiveness depends on the transferability of knowledge across problems, which is particularly challenging for CMOPs with diverse objective landscapes and feasible-region structures. 
\textbf{Optimizer pretraining} instead seeks to directly acquire generalizable search strategies through performance-driven meta-training~\citep{lange2023les,li2024pom,han2025epom} or learning from optimization trajectories~\citep{chen2022optformer,mashkaria2023bonet,song2025ribbo,lange2024evotf}. In particular, Algorithm Modelization~\citep{yao2026am} integrates heterogeneous algorithmic experience into a unified trainable optimizer and further refines its search capabilities through optimization feedback. Despite promising generalization capabilities and recent extensions to multi-objective optimization~\citep{hong2026ppm,zhang2026tamo}, how to learn search strategies that dynamically coordinate feasibility, convergence, and diversity across heterogeneous CMOPs and decision-space dimensionalities remains underexplored.

\section{UniCMO}
\label{sec:method}

\begin{figure*}[t]
    \centering
    \includegraphics[width=\textwidth]{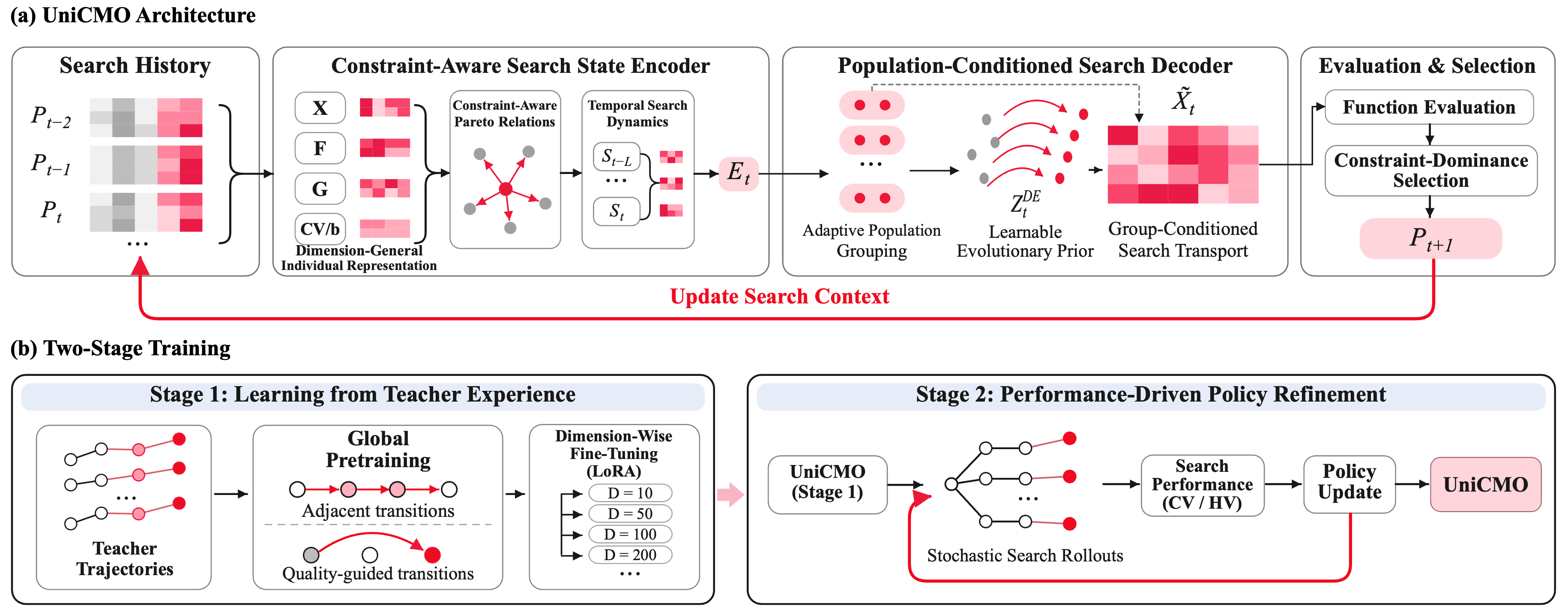}
    \caption{Overview of UniCMO. (a) Model architecture and closed-loop optimization process. (b) Two-stage training framework for teacher-guided learning and performance-driven policy refinement.}
    \label{fig:framework}
\end{figure*}


To develop a generalizable and scalable optimizer, UniCMO reuses the population evolution trajectories of CMOEAs with complementary search strengths and formulates search knowledge acquisition as conditional population generation. Specifically, the model uses current and historical populations from teacher trajectories as inputs and subsequent populations as supervision targets to learn state-conditioned candidate generation strategies.

Let $P_t=(\mathbf{X}_t,\mathbf{F}_t,\mathbf{G}_t)$ denote the evaluated population at generation $t$, where $\mathbf{X}_t\in\mathbb{R}^{N\times D}$, $\mathbf{F}_t\in\mathbb{R}^{N\times M}$, and $\mathbf{G}_t\in\mathbb{R}^{N\times C}$ are the decision, objective, and constraint matrices of $N$ individuals, respectively, with row $i$ of $\mathbf{G}_t$ storing $\mathbf{c}(\mathbf{x}_{t,i})$. To account for both the current population and recent search progress, we define the search context as
\begin{equation}
\mathcal{H}_t=
\big((P_\ell,\mathbf{r}_\ell)\big)_{\ell=t-L+1}^{t},
\label{eq:search_context}
\end{equation}
where $L$ is the history length and $\mathbf{r}_\ell$ describes changes in constraint satisfaction, objective quality, and population distributions between consecutive observed populations. The history is padded with the initial population when necessary. As illustrated in Figure~\ref{fig:framework}(a), UniCMO learns a stochastic candidate generation strategy $\pi_\theta$ through an encoder--decoder architecture:
\begin{equation}
\begin{aligned}
\mathbf{E}_t&=\operatorname{Encoder}_{\theta}(\mathcal{H}_t),\\
\widetilde{\mathbf{X}}_t&=\pi_\theta(\mathcal{H}_t;\boldsymbol{\xi}_t)=\operatorname{Decoder}_{\theta}(\mathbf{X}_t,\mathbf{E}_t;\boldsymbol{\xi}_t),
\end{aligned}
\label{eq:framework}
\end{equation}
where $\mathbf{E}_t$ is the search state representation, $\widetilde{\mathbf{X}}_t$ is the generated candidate matrix, and $\boldsymbol{\xi}_t$ denotes search randomness. The encoder (Section~\ref{sec:encoder}) extracts dimension-general, constraint-aware search representations to facilitate cross-problem knowledge sharing, while the decoder (Section~\ref{sec:decoder}) combines these representations with the current population to generate candidates adapted to the decision space of the target problem.

During optimization, model-generated candidates are combined with auxiliary evolutionary candidates and evaluated. Environmental selection based on constraint dominance~\citep{deb2002nsga2} forms the next population, which updates the search context. As illustrated in Figure~\ref{fig:framework}(b), UniCMO adopts a two-stage training framework (Section~\ref{sec:training}) that first learns search strategies from teacher trajectories and subsequently explores their refinement through optimization feedback. During inference, model parameters remain fixed, and search proceeds until the evaluation budget $B$ is exhausted (Algorithm~\ref{alg:app_inference}).

\subsection{Constraint-Aware Search State Encoder}
\label{sec:encoder}

To facilitate search knowledge sharing across heterogeneous CMOPs, the encoder needs to accommodate varying problem dimensionalities while capturing the search information required to coordinate feasibility, convergence, and diversity. In particular, the search utility of a candidate depends not only on its own objective values and constraint satisfaction, but also on its relationships with other candidates and the evolving search state. We therefore construct a hierarchical search state encoder that integrates dimension-general individual representations, constraint-aware population relations, and temporal search dynamics.

\paragraph{Dimension-General Individual Representation.}
Decision variables, objectives, and constraints vary in dimensionality and numerical scale across CMOPs. To establish a shared representation space, inspired by normalized search features and cross-dimensional parameter sharing~\citep{li2024pom,lange2024evotf}, we normalize each quantity using initial-population statistics and augment each scalar with its relative dimensional position. Rather than directly encoding variable-length vectors, we apply coordinate-shared feature networks and aggregate the resulting features through mean and max pooling. Separate networks for decision, objective, and constraint information yield fixed-dimensional embeddings $\mathbf{e}_{\ell,i}^{x}$, $\mathbf{e}_{\ell,i}^{f}$, and $\mathbf{e}_{\ell,i}^{g}$ for individual $i$ at generation $\ell$.

Since constraint satisfaction directly affects the search utility of candidates in CMOPs, we additionally incorporate the constraint violation $CV_{\ell,i}=CV(\mathbf{x}_{\ell,i})$ from Eq.~\eqref{eq:cv}, where $\mathbf{x}_{\ell,i}$ is the decision vector of individual $i$, and the feasibility indicator $b_{\ell,i}=\mathbb{I}[\log(1+CV_{\ell,i})\leq\varepsilon]$. The constraint-aware individual representation is
\begin{equation}
\begin{aligned}
\mathbf{e}_{\ell,i}=\psi_{\mathrm{ind}}\big([&
\mathbf{e}_{\ell,i}^{x};
\mathbf{e}_{\ell,i}^{f};
\mathbf{e}_{\ell,i}^{g};
\log(1+CV_{\ell,i});b_{\ell,i}]\big),
\end{aligned}
\label{eq:individual_representation}
\end{equation}
where $\psi_{\mathrm{ind}}$ is a feature projection network, $\varepsilon$ is a numerical tolerance, and semicolons denote concatenation. This representation enables parameter sharing across problem dimensionalities while preserving distinct decision, objective, and constraint information for subsequent population relation modeling.

\paragraph{Constraint-Aware Pareto Relations and Search Dynamics.}
Although individual representations provide dimension-general search information, the search utility of an individual is inherently relational in CMOPs. For instance, feasible individuals in sparsely covered objective regions may contribute to CPF coverage, whereas infeasible individuals with promising objective values may facilitate the exploration of new feasible regions. Such differentiated search utilities depend on the interplay between constraint satisfaction, Pareto trade-offs, and population distributions. Inspired by EvoTF~\citep{lange2024evotf}, we employ an attention-based population encoder~\citep{vaswani2017attention} over constraint-aware individual representations to implicitly model these relationships without reducing candidate utility to a predefined scalar fitness. Furthermore, since the search priorities of feasibility, convergence, and diversity may change throughout optimization, we incorporate a temporal encoder to capture historical population evolution and search trends.

Let $\mathbf{H}_\ell$ collect the individual embeddings at generation $\ell$, and let $\mathbf{u}_\ell=\psi_{\mathrm{trend}}(\mathbf{r}_\ell)$ denote the projected search trend. Population attention captures interactions among individuals before pooling them into a population embedding $\mathbf{s}_\ell$. The temporal encoder subsequently models the evolution of population embeddings together with their corresponding search trends:
\begin{equation}
\begin{aligned}
\mathbf{s}_\ell
&=\psi_{\mathrm{pop}}\left(
\operatorname{Pool}
(\operatorname{Enc}_{\mathrm{pop}}(\mathbf{H}_\ell))
\right),\\
\mathbf{h}_t^{\mathrm{time}}
&=\operatorname{Enc}_{\mathrm{time}}\left(
(\mathbf{s}_\ell+\mathbf{u}_\ell)_{\ell=t-L+1}^{t}
\right)_{\mathrm{last}},\\
\mathbf{c}_t
&=\psi_{\mathrm{ctx}}(
[\mathbf{h}_t^{\mathrm{time}};\mathbf{u}_t;\mathbf{d}_t]),
\end{aligned}
\label{eq:population_temporal}
\end{equation}
where $\operatorname{Enc}_{\mathrm{pop}}$ and $\operatorname{Enc}_{\mathrm{time}}$ denote the population and temporal encoders, respectively, $\operatorname{Pool}$ concatenates mean and max pooling over individuals, and $\mathbf{d}_t$ encodes the problem dimensionalities.

The resulting global context $\mathbf{c}_t$ integrates constraint-aware population relations, historical search dynamics, and problem dimensionality. The encoder returns $\mathbf{E}_t=(\mathbf{H}_t,\mathbf{c}_t)$, retaining individual characteristics alongside the global search context. This hierarchical representation provides a shared search information space across heterogeneous CMOPs while allowing the decoder (Section~\ref{sec:decoder}) to account for both individual and population-level search requirements. Detailed feature construction and encoder implementation are provided in Appendix~\ref{app:encoder}.

\subsection{Population-Conditioned Search Decoder}
\label{sec:decoder}

While the encoder facilitates search knowledge sharing across heterogeneous CMOPs, effective candidate generation must translate this shared knowledge into search behaviors adapted to specific population structures and decision spaces. Moreover, individuals within the same population may have different search requirements for coordinating feasibility, convergence, and diversity. To address these challenges, UniCMO learns adaptive population grouping to characterize differentiated search requirements, constructs a learnable evolutionary prior to exploit problem-specific population structures, and employs group-conditioned flow matching to learn more flexible search behaviors.

\paragraph{Adaptive Population Grouping.}
Individuals within a population may contribute differently to optimization, such as exploring new feasible regions, improving convergence, or enhancing CPF coverage. Inspired by multi-population and multi-archive CMOEAs~\citep{li2019ctaea,tian2021ccmo}, we introduce $K$ latent search groups to model these differentiated search requirements. Individual associations and group representations are learned from individual embeddings $\mathbf{e}_{t,i}$ and the global search context $\mathbf{c}_t$:
\begin{equation}
\begin{aligned}
\mathbf{A}_t&=\operatorname{Balance}\left(
(\psi_{\mathrm{route}}([\mathbf{e}_{t,i};\mathbf{c}_t]))_{i=1}^{N}\right),\\
\mathbf{h}_{t,k}&=\psi_{\mathrm{group}}\left(\left[
\frac{\sum_{i=1}^{N}A_{t,i,k}\mathbf{e}_{t,i}}{\sum_{i=1}^{N}A_{t,i,k}};\mathbf{c}_t\right]\right),
\end{aligned}
\label{eq:adaptive_grouping}
\end{equation}
where $\mathbf{A}_t\in[0,1]^{N\times K}$ is the soft assignment matrix and $A_{t,i,k}$ denotes the association weight of individual $i$ with group $k$, satisfying $\sum_{k=1}^{K}A_{t,i,k}=1$. Balanced normalization encourages group utilization, and each group aggregates individual information according to these weights. Rather than assigning predefined search roles, the model learns group-specific search behaviors, with soft assignments allowing individuals to combine multiple behaviors according to their search requirements.

\paragraph{Learnable Evolutionary Prior.}
Although the learned group representations characterize search requirements in a shared feature space, candidate generation must operate in the decision space of the target problem. To bridge these two spaces, we draw on differential evolution (DE)~\citep{storn1997de}, which constructs search directions from differences between population members and naturally accommodates varying decision-space dimensionalities. Inspired by adaptive evolutionary operators~\citep{tanabe2013success,li2024pom}, we learn group-specific scaling factors $\alpha_{t,k}^{\mathrm{grp}}$ and crossover probabilities $\beta_{t,k}^{\mathrm{grp}}$ from $[\mathbf{h}_{t,k};\mathbf{c}_t]$ to control the magnitude of differential updates and the extent of crossover, respectively. Individual parameters are obtained as $\alpha_{t,i}=\sum_k A_{t,i,k}\alpha_{t,k}^{\mathrm{grp}}$ and $\beta_{t,i}=\sum_k A_{t,i,k}\beta_{t,k}^{\mathrm{grp}}$.

Let $\bar{\mathbf{x}}_{t,i}$ denote the normalized decision vector of individual $i$. We sample three distinct donor indices $a_i,b_i,c_i$ from the other population members and draw a binary crossover mask $\mathbf{m}_{t,i}$ using $\beta_{t,i}$, with at least one coordinate selected. The prior candidate is generated by
\begin{equation}
\begin{aligned}
\mathbf{x}_{t,i}^{\mathrm{mut}}&=\bar{\mathbf{x}}_{t,a_i}+\alpha_{t,i}(\bar{\mathbf{x}}_{t,b_i}-\bar{\mathbf{x}}_{t,c_i}),\\
\mathbf{z}_{t,i}&=\operatorname{clip}\left(\bar{\mathbf{x}}_{t,i}+\mathbf{m}_{t,i}\odot(\mathbf{x}_{t,i}^{\mathrm{mut}}-\bar{\mathbf{x}}_{t,i})\right),
\end{aligned}
\label{eq:evolutionary_prior}
\end{equation}
where $\odot$ denotes element-wise multiplication and clipping restricts candidates to the numerical range of the normalized decision representation. A straight-through estimator~\citep{bengio2013estimating} enables gradient-based learning of the crossover probability. Applying this stochastic operation to all individuals yields the prior candidate matrix $\mathbf{Z}_t^{\mathrm{DE}}$. The evolutionary prior thus exploits problem-specific population structures while adapting candidate generation to individual search requirements.

\paragraph{Group-Conditioned Search Transport.}
While the evolutionary prior provides a problem-adaptive starting distribution for candidate generation, its expressiveness remains limited by predefined differential mutation and crossover operations. To learn search behaviors beyond these handcrafted operations, we employ conditional flow matching~\citep{lipman2023flow,tong2024improving} to learn a transformation from the prior distribution toward the distribution of subsequent teacher populations.

To adapt this transformation to differentiated search requirements, we reuse the group representations and soft assignments to construct individual conditioning vectors $\bar{\mathbf{h}}_{t,i}=\sum_k A_{t,i,k}\mathbf{h}_{t,k}$ and collect them in $\bar{\mathbf{H}}_t$. Given continuous transport time $\tau\in[0,1]$ within a single candidate generation process, we define
\begin{equation}
\frac{\mathrm{d}\mathbf{U}_t(\tau)}{\mathrm{d}\tau}
=v_\theta(\mathbf{U}_t(\tau),\tau\mid\mathbf{c}_t,\bar{\mathbf{H}}_t),\quad
\mathbf{U}_t(0)=\mathbf{Z}_t^{\mathrm{DE}},
\label{eq:conditional_transport}
\end{equation}
where $v_\theta$ is a learned velocity field. Analogous to the dimension-general representation in the encoder, the velocity field employs a coordinate-shared network that predicts the velocity of each decision coordinate from its current value, relative position, transport time, and global and individual conditioning information. This design enables parameter sharing in candidate generation across different decision-space dimensionalities. Integrating to $\tau=1$, followed by inverse normalization and boundary clipping, yields the candidate matrix $\widetilde{\mathbf{X}}_t$. Decoder implementation details are provided in Appendix~\ref{app:decoder}.

\subsection{Training UniCMO}
\label{sec:training}

As illustrated in Figure~\ref{fig:framework}(b), UniCMO adopts a two-stage training framework that combines learning from complementary teacher experience with performance-driven strategy refinement~\citep{lange2024evotf,yao2026am}. The first stage acquires shared search knowledge and accommodates dimension-specific search requirements, while the second stage explores further improvements through feedback from the model's own search. Closed-loop optimization performance on validation tasks guides model selection.

\paragraph{Stage 1: Learning from Teacher Experience.}
Although different CMOPs share common search knowledge, teacher algorithms exhibit heterogeneous search strengths, and search requirements vary across decision-space dimensionalities. To effectively integrate complementary teacher experience while accommodating such variations, we first conduct global pretraining on teacher trajectories across dimensionalities, followed by dimension-wise fine-tuning.

\textit{Global Pretraining.}
Given the complementary strengths of different CMOEAs, learning indiscriminately from multiple teachers may introduce conflicting learning signals. We therefore select a teacher algorithm for each training problem family (Section~\ref{sec:experimental_setup}) and pretrain UniCMO on the selected optimization trajectories across multiple dimensionalities. Given a teacher trajectory $\mathcal{T}=(P_0^{\mathrm{T}},\ldots,P_T^{\mathrm{T}})$, we construct the search context from observed populations and use a subsequent population as the supervision target. Since populations are unordered, we align the prior candidates with the normalized target population through optimal transport matching~\citep{tong2024improving}, obtaining the target decision matrix $\mathbf{Y}^*$.

Following conditional flow matching, we construct a linear reference path $\mathbf{U}_\tau^{\mathrm{ref}}=(1-\tau)\mathbf{Z}_t^{\mathrm{DE}}+\tau\mathbf{Y}^*$, where $\tau\sim\mathcal{U}(0,1)$, and jointly train the model by minimizing the discrepancy between the predicted and reference velocities:
\begin{equation}
\begin{aligned}
\mathcal{L}_{\mathrm{CFM}}(\theta)=\mathbb{E}\Bigg[
\frac{1}{ND}\Big\|&v_\theta(\mathbf{U}_\tau^{\mathrm{ref}},\tau\mid\mathbf{c}_t,\bar{\mathbf{H}}_t)\\
&-(\mathbf{Y}^*-\mathbf{Z}_t^{\mathrm{DE}})\Big\|_F^2\Bigg],
\end{aligned}
\label{eq:cfm_loss}
\end{equation}
where $\|\cdot\|_F$ is the Frobenius norm and the expectation is over teacher trajectories, history windows, prior samples, and transport times.

While adjacent population transitions capture individual search behaviors of teacher algorithms, high-quality future populations reflect optimization progress accumulated over multiple search decisions. To gradually acquire both forms of search knowledge, we introduce quality-guided progressive trajectory learning. A population quality function $Q(P)$ measures constraint-violation reduction when no feasible solutions exist and considers feasibility, convergence, and diversity otherwise. Given a maximum lookahead span $H$, the primary criterion for selecting a subsequent teacher population is
\begin{equation}
t^*=\arg\max_{j\in\{t+1,\ldots,\min(t+H,T)\}}Q(P_j^{\mathrm{T}}).
\label{eq:keyframe_selection}
\end{equation}
We reorganize history windows and supervision targets through recursive key-state selection, endpoint retention, and sampling. Starting with adjacent-transition learning ($H=1$), we progressively increase $H$ according to training progress and the model's ability to learn longer-span transitions~\citep{bengio2009curriculum}. This allows the model to progressively learn from higher-quality search outcomes beyond individual population transitions while retaining the objective in Eq.~\eqref{eq:cfm_loss}. The lookahead span is used exclusively for offline supervision. Details of optimal transport matching, population quality evaluation, and trajectory learning are provided in Appendix~\ref{app:teacher_learning}.

\textit{Dimension-Wise Fine-Tuning.}
While global pretraining facilitates search knowledge sharing across dimensionalities, joint learning may obscure dimension-specific search requirements. Starting from the globally pretrained model, we group the existing teacher trajectories by decision-space dimensionality and learn dimension-specific low-rank parameter updates using LoRA~\citep{hu2022lora}, while retaining the training objective in Eq.~\eqref{eq:cfm_loss}. This enables dimension-specific adaptation while preserving the shared search knowledge acquired during global pretraining.

\paragraph{Stage 2: Performance-Driven Policy Refinement.}
Learning from teacher trajectories enables UniCMO to acquire existing search strategies, but accurately imitating teacher behaviors does not necessarily translate into effective optimization under the search states encountered by the model itself. We therefore explore further strategy refinement based on actual optimization performance. Starting from the model trained in Stage 1, we generate multiple stochastic search branches from a common evaluated search context on synthetic CMOPs derived from the training problems. Each branch executes consecutive population updates using the current policy with different search randomness under identical evaluation budgets.

To account for different search requirements in CMOPs, branch performance is measured by constraint-violation reduction when no feasible solution is found and by the local hypervolume of feasible non-dominated solutions under a shared reference scale otherwise. Relative branch performance provides learning signals for policy-gradient updates, with KL regularization relative to a fixed reference policy to limit deviations from acquired search knowledge. Updated policies are assessed on separate synthetic validation tasks. Details of the search rollouts and validation procedure are provided in Appendix~\ref{app:policy_refinement}.

\begin{table*}[t]
\centering
\caption{Same-family generalization across different decision-space dimensionalities (10,000 FEs). HV, FR, and CV denote hypervolume ratio, feasibility ratio, and mean constraint violation, respectively. The best and second-best distinct values are marked in \textbf{bold} and \underline{underline}. \#Best counts best results across all metric--dimension combinations, including ties. Teachers and UniCMO are highlighted in light blue and light red, respectively. \beatteacher{Red values} indicate strict improvements over the best-performing teacher in each column.}
\label{tab:same_family}

\small
\setlength{\tabcolsep}{3.5pt}
\renewcommand{\arraystretch}{1.12}

\resizebox{\textwidth}{!}{
\begin{tabular}{ll*{12}{r}c}
\toprule

& & \multicolumn{3}{c}{$D=10$}
  & \multicolumn{3}{c}{$D=50$}
  & \multicolumn{3}{c}{$D=100$}
  & \multicolumn{3}{c}{$D=200$}
  & \\

\cmidrule(lr){3-5}
\cmidrule(lr){6-8}
\cmidrule(lr){9-11}
\cmidrule(lr){12-14}

\textbf{Category} & \textbf{Algorithm}
& HV $\uparrow$ & FR $\uparrow$ & CV $\downarrow$
& HV $\uparrow$ & FR $\uparrow$ & CV $\downarrow$
& HV $\uparrow$ & FR $\uparrow$ & CV $\downarrow$
& HV $\uparrow$ & FR $\uparrow$ & CV $\downarrow$
& \textbf{\#Best} $\uparrow$\\

\midrule

CMOO
& CCMO
& 0.4644 & \bestscore{1.000} & \bestscore{0}
& 0.2082 & \secondscore{0.536} & 73.92
& 0.0003 & 0.519 & $1.12{\times}10^3$
& 0.0000 & 0.200 & $1.42{\times}10^4$
& 2\\

& C-TAEA
& 0.4305 & \secondscore{0.973} & \secondscore{0.0199}
& 0.1442 & \secondscore{0.536} & 144.9
& 0.0000 & 0.250 & $1.99{\times}10^3$
& 0.0000 & 0.120 & $1.55{\times}10^4$
& 0\\

& MCCMO
& \bestscore{0.4869} & 0.572 & 0.9472
& 0.1767 & 0.437 & 106.7
& 0.0010 & 0.308 & $1.27{\times}10^3$
& 0.0000 & 0.200 & $1.18{\times}10^4$
& 1\\

& PPS
& 0.3731 & 0.442 & 1.148
& 0.0000 & 0.273 & 697.9
& 0.0000 & 0.273 & $6.66{\times}10^3$
& 0.0000 & 0.200 & $3.42{\times}10^4$
& 0\\

\midrule

CMOO/MOO
& NSGA-II
& 0.4296 & \bestscore{1.000} & \bestscore{0}
& 0.1465 & 0.500 & 49.34
& 0.0084 & \secondscore{0.527} & $1.10{\times}10^3$
& 0.0000 & 0.200 & $1.17{\times}10^4$
& 2\\

& GDE3
& 0.2017 & 0.458 & $1.36{\times}10^4$
& 0.0000 & 0.273 & $8.09{\times}10^4$
& 0.0000 & 0.273 & $1.65{\times}10^5$
& 0.0000 & 0.200 & $3.65{\times}10^5$
& 0\\

\midrule

MOO
& SPEA2
& 0.4450 & 0.461 & 0.6822
& 0.1779 & 0.393 & 60.98
& 0.0004 & 0.291 & 958.4
& 0.0000 & 0.200 & $1.37{\times}10^4$
& 0\\

& MOEA/D-DE
& 0.3985 & 0.478 & 1.374
& 0.0000 & 0.273 & 660.1
& 0.0000 & 0.273 & $7.74{\times}10^3$
& 0.0000 & 0.200 & $3.42{\times}10^4$
& 0\\

\midrule

DE
& DE-WS
& 0.2526 & 0.707 & 0.4615
& 0.0045 & 0.449 & $1.17{\times}10^3$
& 0.0000 & 0.273 & $1.86{\times}10^4$
& 0.0000 & 0.200 & $9.81{\times}10^4$
& 0\\

& jDE-WS
& 0.3033 & 0.638 & 0.6756
& 0.0078 & 0.458 & 639.0
& 0.0000 & 0.275 & $7.42{\times}10^3$
& 0.0000 & 0.200 & $1.18{\times}10^4$
& 0\\

\midrule

Learning-based
& AM
& 0.2733 & 0.6578 & 0.7320
& 0.2735 & 0.4732 & 21.13
& 0.1077 & 0.3123 & 732.05
& 0.0037 & 0.400 & 137.52
& 0\\

& EvoTF
& 0.1705 & 0.4537 & 0.7123
& 0.1327 & 0.3785 & 53.55
& 0.0183 & 0.2752 & 532.03
& 0.0005 & 0.377 & 173.23
& 0\\

\midrule

\teacherrow
Teachers
& CMOEA-CD
& 0.4661 & 0.750 & 0.6239
& 0.1982 & 0.530 & 80.85
& 0.0004 & 0.386 & 859.4
& 0.0000 & 0.200 & $1.50{\times}10^4$
& 0\\

\teacherrow
& ILCMO
& 0.3780 & 0.686 & 0.6435
& \secondscore{0.2816} & \bestscore{0.545} & \secondscore{11.86}
& \bestscore{0.2339} & 0.525 & \bestscore{24.74}
& \secondscore{0.1970} & \bestscore{0.500} & \bestscore{56.85}
& \secondscore{5}\\

\teacherrow
& LCMEA
& 0.4593 & 0.767 & 0.6887
& 0.2402 & 0.511 & 16.10
& \secondscore{0.1380} & 0.517 & \secondscore{37.96}
& 0.0766 & \secondscore{0.436} & \secondscore{119.9}
& 0\\

\midrule

\oursrow
\textbf{Ours}
& \textbf{UniCMO}
& \beatteacher{\secondscore{0.4764}}
& 0.729
& \beatteacher{0.4952}
& \beatteacher{\bestscore{0.3223}}
& \bestscore{0.545}
& \beatteacher{\bestscore{8.95}}
& 0.1250
& \beatteacher{\bestscore{0.531}}
& 46.83
& \beatteacher{\bestscore{0.2177}}
& \bestscore{0.500}
& $1.03{\times}10^4$
& \beatteacher{\bestscore{6}}\\

\bottomrule
\end{tabular}}
\end{table*}

\section{Experiments}
\label{sec:experiments}

We evaluate the generalization and dimensional scalability of UniCMO and investigate how teacher experience, model architecture, and training strategies contribute to its optimization capabilities through four research questions:
\begin{itemize}
    \item \textbf{RQ1: Generalization and Scalability.} How effectively does UniCMO solve unseen CMOPs across different decision-space dimensionalities?
    \item \textbf{RQ2: Teacher Knowledge Acquisition.} How do the selection and combination of teacher experience affect search knowledge acquisition?
    \item \textbf{RQ3: Architectural Effectiveness.} How do the key architectural designs contribute to optimization performance?
    \item \textbf{RQ4: Training Effectiveness.} How do dimension-wise fine-tuning and performance-driven refinement affect the optimization capabilities acquired through global pretraining?
\end{itemize}

\begin{table*}[t]
\centering
\caption{Out-of-distribution generalization across different decision-space dimensionalities (10,000 FEs).}
\label{tab:ood_generalization}

\small
\setlength{\tabcolsep}{3.5pt}
\renewcommand{\arraystretch}{1.12}

\resizebox{\textwidth}{!}{
\begin{tabular}{ll*{12}{r}c}
\toprule

& & \multicolumn{3}{c}{$D=10$}
  & \multicolumn{3}{c}{$D=50$}
  & \multicolumn{3}{c}{$D=100$}
  & \multicolumn{3}{c}{$D=200$}
  & \\

\cmidrule(lr){3-5}
\cmidrule(lr){6-8}
\cmidrule(lr){9-11}
\cmidrule(lr){12-14}

\textbf{Category} & \textbf{Algorithm}
& HV $\uparrow$ & FR $\uparrow$ & CV $\downarrow$
& HV $\uparrow$ & FR $\uparrow$ & CV $\downarrow$
& HV $\uparrow$ & FR $\uparrow$ & CV $\downarrow$
& HV $\uparrow$ & FR $\uparrow$ & CV $\downarrow$
& \textbf{\#Best} $\uparrow$\\

\midrule

CMOO
& CCMO
& 0.2840 & \bestscore{0.865} & \bestscore{0.1540}
& 0.0819 & 0.724 & \secondscore{11.02}
& 0.0308 & \secondscore{0.760} & \secondscore{42.26}
& 0.0000 & \secondscore{0.580} & 127.5
& \secondscore{2}\\

& C-TAEA
& 0.1861 & 0.667 & 3.862
& 0.0263 & 0.554 & 981.2
& 0.0054 & 0.492 & $1.33{\times}10^3$
& 0.0000 & 0.487 & $1.89{\times}10^4$
& 0\\

& MCCMO
& 0.1990 & 0.434 & 121.7
& 0.0487 & 0.393 & $1.03{\times}10^4$
& 0.0021 & 0.379 & $1.29{\times}10^4$
& 0.0000 & 0.373 & $1.70{\times}10^4$
& 0\\

& PPS
& 0.2427 & 0.409 & 250.1
& 0.0169 & 0.355 & $1.07{\times}10^4$
& 0.0012 & 0.346 & $1.14{\times}10^4$
& 0.0000 & 0.345 & $1.20{\times}10^4$
& 0\\

\midrule

CMOO/MOO
& NSGA-II
& 0.2321 & \secondscore{0.839} & \secondscore{0.2258}
& 0.0587 & \bestscore{0.862} & \bestscore{6.768}
& 0.0291 & \bestscore{0.833} & \bestscore{23.49}
& 0.0054 & \bestscore{0.675} & 76.79
& \bestscore{5}\\

& GDE3
& 0.2097 & 0.589 & 292.4
& 0.0057 & 0.493 & $1.45{\times}10^4$
& 0.0017 & 0.492 & $1.18{\times}10^4$
& 0.0040 & 0.492 & $1.45{\times}10^4$
& 0\\

\midrule

MOO
& SPEA2
& 0.2241 & 0.392 & 206.5
& 0.0711 & 0.330 & $1.14{\times}10^4$
& 0.0029 & 0.344 & $1.09{\times}10^4$
& 0.0000 & 0.343 & $1.30{\times}10^4$
& 0\\

& MOEA/D-DE
& 0.2280 & 0.395 & 261.2
& 0.0173 & 0.352 & $1.07{\times}10^4$
& 0.0008 & 0.346 & $1.15{\times}10^4$
& 0.0000 & 0.348 & $1.32{\times}10^4$
& 0\\

\midrule

DE
& DE-WS
& 0.1857 & 0.666 & 6.685
& 0.0065 & 0.505 & 61.89
& 0.0000 & 0.503 & 100.5
& 0.0000 & 0.504 & 164.1
& 0\\

& jDE-WS
& 0.2357 & 0.655 & 7.604
& 0.0353 & 0.535 & 63.28
& 0.0000 & 0.504 & 123.2
& 0.0000 & 0.503 & 246.1
& 0\\

\midrule

Learning-based
& AM
& 0.1732 & 0.5327 & 20.74
& 0.0727 & 0.5211 & 173.23
& 0.0003 & 0.5105 & 127.13
& 0.0027 & 0.4107 & \secondscore{53.10}
& 0\\

& EvoTF
& 0.1577 & 0.4377 & 53.21
& 0.0027 & 0.3725 & 234.03
& 0.0000 & 0.3133 & 201.05
& 0.0003 & 0.3520 & 67.20
& 0\\

\midrule

\teacherrow
Teachers
& CMOEA-CD
& \secondscore{0.3371} & 0.509 & 11.85
& \secondscore{0.1108} & 0.389 & 252.3
& 0.0376 & 0.399 & 144.8
& 0.0000 & 0.387 & 131.9
& 0\\

\teacherrow
& ILCMO
& 0.2709 & 0.675 & 2.069
& 0.0768 & 0.551 & 25.19
& \secondscore{0.0740} & 0.547 & 48.49
& \secondscore{0.0709} & 0.547 & 102.9
& 0\\

\teacherrow
& LCMEA
& 0.2582 & 0.652 & 18.64
& 0.0753 & 0.616 & 969.4
& 0.0648 & 0.607 & 770.7
& 0.0477 & 0.524 & $1.59{\times}10^3$
& 0\\

\midrule

\oursrow
\textbf{Ours}
& \textbf{UniCMO}
& \beatteacher{\bestscore{0.3425}}
& 0.673
& \beatteacher{0.572}
& \beatteacher{\bestscore{0.1357}}
& \beatteacher{\secondscore{0.735}}
& 153.17
& \beatteacher{\bestscore{0.0823}}
& \beatteacher{0.6713}
& 72.10
& \beatteacher{\bestscore{0.0825}}
& 0.5373
& \beatteacher{\bestscore{10.035}}
& \beatteacher{\bestscore{5}}\\

\bottomrule
\end{tabular}}
\end{table*}

\subsection{Experimental Setup}
\label{sec:experimental_setup}

\paragraph{Benchmark Problems.}
We consider eight CMOP benchmark families from PlatEMO~\citep{tian2017platemo}, covering diverse objective landscapes, constraint structures, and search difficulties. Training and validation sets are constructed from CF, DAS-CMOP, MW, NCTP, and ZXH-CF, with disjoint problem templates. We assess \textit{same-family generalization} on 11 test problems from MW, NCTP, and ZXH-CF, and \textit{OOD generalization} on 39 test problems from C-DTLZ, LIR-CMOP, and SDC. The training, validation, and test sets contain disjoint problem templates. The benchmark partition is provided in Table~\ref{tab:benchmark_partition} in Appendix~\ref{app:implementation}.

\paragraph{Teacher Selection and Training Corpus.}
We benchmark ten representative CMOEAs on the training problems and retain three well-performing algorithms, CMOEA-CD~\citep{liu2025a}, ILCMO~\citep{zhong2026}, and LCMEA~\citep{si2025}, as candidate teachers. For each training problem family, we select a teacher based on its hypervolume ratio, feasibility ratio, and constraint violation, with the assignment shared across problem templates, dimensionalities, and random seeds within the family. We collect trajectories at eleven decision-space dimensionalities ($D\in\{10,20,\ldots,100,200\}$) with ten random seeds per configuration and a population size of 100. Each trajectory records the initial population and 500 subsequent generations, including all decision variables, objective values, and constraint values. The resulting corpus comprises 6,160 trajectories from 56 problem templates, yielding 3.08 million adjacent population transitions for global pretraining. Details of teacher selection, dimension-wise fine-tuning, and performance-driven learning are provided in Appendices~\ref{app:teacher_learning}, \ref{app:dimension_adaptation}, and~\ref{app:policy_refinement}.

\paragraph{Baselines.}
We compare UniCMO with methods spanning five optimization paradigms: CMOO-specific evolutionary algorithms (CCMO~\citep{tian2021ccmo}, C-TAEA~\citep{li2019ctaea}, MCCMO~\citep{zou2024mccmo}, and PPS~\citep{fan2019pps}), evolutionary algorithms applicable to both CMOO and MOO (NSGA-II~\citep{deb2002nsga2} and GDE3~\citep{kukkonen2005gde3}), classical MOO algorithms (SPEA2~\citep{zitzler2001spea2} and MOEA/D-DE~\citep{li2009moeadde}), scalarization-based differential evolution methods (DE-WS~\citep{storn1997de} and jDE-WS~\citep{brest2006jde}), and learning-based optimizers (AM~\citep{yao2026am} and EvoTF~\citep{lange2024evotf}). We use the official AM model and our own implementation of EvoTF. The three teacher algorithms are also included to assess whether UniCMO can achieve better optimization performance than the algorithms from which it learns.

\paragraph{Evaluation Metrics.}
We evaluate convergence and diversity using the hypervolume ratio (HV), defined as the ratio of the hypervolume~\citep{zitzler1999hv} of the obtained feasible non-dominated solutions to that of a reference CPF. Feasibility is assessed using the feasibility ratio (FR), the proportion of feasible individuals, and mean constraint violation (CV), computed over all individuals using Eq.~\eqref{eq:cv}. Higher HV and FR and lower CV indicate better performance. Problems without a valid reference CPF are excluded from HV aggregation but retained for FR and CV evaluation.

\paragraph{Implementation and Evaluation Protocol.}
The main comparisons (RQ1) use a budget of 10,000 function evaluations (FEs) per run at $D\in\{10,50,100,200\}$. RQ2--RQ4 use a budget of 50,000 FEs, with performance also recorded at 10,000-FE intervals for search-budget analysis. Each problem--dimension configuration is evaluated over five independent runs, reporting the performance of the best population observed within the corresponding evaluation budget. Compared methods use consistent problem formulations, evaluation budgets, and metrics within each experiment. We train on the training set, select models on the validation set, and report final performance on the test sets. RQ1 uses the same complete UniCMO model across all evaluated problem families and dimensionalities, with parameters fixed throughout optimization. Model configurations, training hyperparameters, and experimental settings are provided in Appendix~\ref{app:implementation}.

\providecommand{\beatteacher}[1]{\textcolor[HTML]{A61B29}{#1}}

\subsection{Generalization and Scalability (RQ1)}
\label{sec:generalization}

We evaluate the generalization of UniCMO to unseen CMOPs in both same-family and out-of-distribution settings, as well as its scalability across four decision-space dimensionalities. The same trained UniCMO model is used throughout and compared with representative optimizers, including the teacher algorithms from which it learns.

\paragraph{Same-Family Generalization.}
As shown in Table~\ref{tab:same_family}, UniCMO achieves the largest number of best results (six of 12 metric--dimension combinations) and surpasses the strongest teacher in six combinations. It achieves the highest HV ratio at $D=50$ and $D=200$, and exceeds all three teachers at $D=10$. At $D=100$, its HV ratio is lower than those of ILCMO and LCMEA, although it achieves the highest FR. Across all four dimensionalities, UniCMO consistently outperforms AM and EvoTF in HV.

\paragraph{Out-of-Distribution Generalization.}
On the three unseen problem families (Table~\ref{tab:ood_generalization}), UniCMO achieves the highest HV ratios at all four dimensionalities, improving upon the strongest teacher by 1.6\%, 22.5\%, 11.2\%, and 16.4\%, respectively. It surpasses the strongest teacher in eight of 12 metric--dimension combinations. While NSGA-II achieves better feasibility-related results in several settings, UniCMO maintains FR above 0.5 across all dimensionalities and achieves the lowest CV at $D=200$. These results indicate that UniCMO's advantage on unseen families is particularly evident in CPF approximation.

\paragraph{Scalability.}
The HV ratios of most conventional evolutionary algorithms deteriorate substantially as dimensionality increases, often approaching zero. UniCMO retains positive HV ratios across all evaluated dimensionalities and achieves the highest HV at $D=200$ in both generalization settings (0.2177 and 0.0825), although its CV remains substantial in the same-family setting. Across both settings, UniCMO achieves the highest HV in six of eight comparisons.

\finding{1}
{Complementary teacher experience supports generalization and dimensional scalability}
{A single UniCMO model surpasses the strongest teacher in seven of eight HV settings and achieves the highest HV across all four evaluated dimensionalities on unseen problem families.}

\subsection{Teacher Knowledge Acquisition (RQ2)}
\label{sec:teacher_analysis}

Teacher algorithms exhibit complementary strengths across dimensionalities and search progress (Figure~\ref{fig:teacher_heterogeneity} in Appendix~\ref{app:rq2_analysis}). We therefore investigate how the selection and combination of teacher experience affect search knowledge acquisition.
\begin{figure*}[t]
    \centering
    \includegraphics[width=0.95\textwidth]{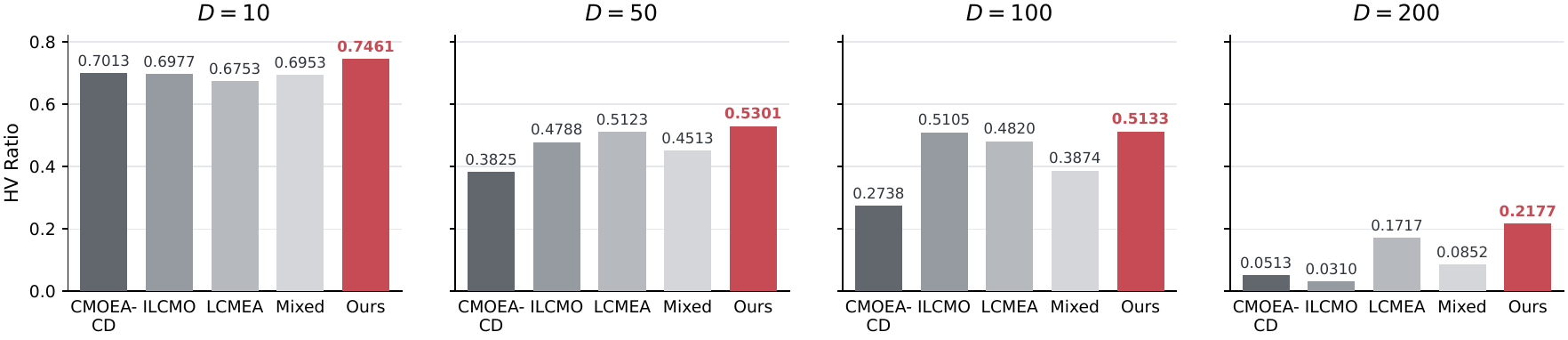}
    \caption{Comparison of teacher learning strategies across decision-space dimensionalities. HV ratios are reported on the same-family benchmarks under a budget of 50,000 FEs. Red bars denote UniCMO with family-wise teacher selection.}
    \label{fig:teacher_specialization}
\end{figure*}

\paragraph{Effect of Teacher Selection.}
We compare three ways of organizing teacher experience: \textit{Single-Teacher Learning}, which uses trajectories from one teacher (CMOEA-CD, ILCMO, or LCMEA) for all training problems, \textit{All-Teacher Mixed}, which uses trajectories from all three teachers for every training problem, and \textit{Family-Wise Teacher Selection} (UniCMO), which selects one teacher for each problem family according to its optimization performance. This comparison examines whether selectively learning from complementary teacher experience is more effective than learning from all available teacher trajectories.

Figure~\ref{fig:teacher_specialization} shows that the best single-teacher configuration varies with dimensionality: CMOEA-CD performs best at $D=10$, ILCMO at $D=100$, and LCMEA at $D=50$ and $200$. Despite using more teacher experience, All-Teacher Mixed achieves lower HV ratios than the best single-teacher configuration at every evaluated dimensionality. In contrast, UniCMO achieves the highest HV ratios across all four dimensionalities, with particularly pronounced gains over the best single-teacher configuration at $D=200$ (0.1717 to 0.2177). These results suggest that family-wise teacher selection can better exploit complementary search knowledge than simply increasing the amount of teacher data.

\paragraph{Gradient Alignment among Teachers.}
To further understand why mixing teacher experience may limit knowledge acquisition, we analyze pairwise cosine similarities between teacher gradients during global pretraining. Figure~\ref{fig:rq2_gradient_conflict} in Appendix~\ref{app:rq2_analysis} shows that both teacher pairs involving LCMEA exhibit negative mean gradient similarities. These results suggest that different teacher search strategies may produce conflicting learning signals, potentially limiting the exploitation of complementary teacher knowledge during joint learning.

\finding{2}
{Family-wise teacher selection facilitates complementary knowledge acquisition}
{Selecting teachers according to their strengths across problem families outperforms single-teacher learning and all-teacher mixing at every evaluated dimensionality, while negative gradient alignment between some teachers suggests potential interference during joint learning.}
\begin{table}[t]
\centering
\caption{Ablation study of UniCMO at $D=100$ under a budget of 50,000 FEs.}
\label{tab:ablation}

\small
\setlength{\tabcolsep}{3.5pt}
\renewcommand{\arraystretch}{1.12}

\resizebox{\columnwidth}{!}{
\begin{tabular}{lrrr}
\toprule
\textbf{Model Variant}
& HV $\uparrow$
& FR $\uparrow$
& CV $\downarrow$\\

\midrule

\oursrow
\textbf{UniCMO (Full Architecture)}
& \bestscore{0.5133}
& \bestscore{0.5333}
& \bestscore{21.8396}\\

\midrule

w/o Historical Context
& 0.4707
& 0.4577
& 33.2105\\

w/o Constraint Features
& 0.4523
& \secondscore{0.5030}
& \secondscore{27.3420}\\

w/o Population Interaction
& \secondscore{0.5013}
& 0.4725
& 31.5307\\

w/o Evolutionary Prior
& 0.4320
& 0.4733
& 28.1305\\

\bottomrule
\end{tabular}}
\end{table}

\subsection{Architectural Effectiveness (RQ3)}
\label{sec:ablation}

We assess the contribution of the architectural designs to population evolution through component-wise ablations and search-budget analysis.

\paragraph{Architectural Ablation.}
To assess the contribution of individual architectural components, we compare the complete architecture with four variants: \textit{w/o Historical Context} ($L=1$), \textit{w/o Constraint Features} (removing constraint-matrix $\mathbf{G}$ features), \textit{w/o Population Interaction} (removing individual-to-individual attention), and \textit{w/o Evolutionary Prior} (removing the evolutionary prior from candidate generation). All variants are evaluated at $D=100$ under a budget of 50,000 FEs.

As shown in Table~\ref{tab:ablation}, the complete architecture performs best across all three metrics. Removing the evolutionary prior and constraint-matrix features reduces HV by 15.8\% and 11.9\%, respectively, supporting the use of problem-specific population structures and explicit constraint information. Removing historical context also degrades HV and FR, while removing population interaction has a smaller effect on HV but substantially worsens FR and CV. These results support the complementary roles of search state modeling and population-conditioned candidate generation.

\begin{table}[t]
\centering
\caption{Effect of cumulative training strategies on HV ratio under a budget of 50,000 FEs.}
\label{tab:training_ablation}

\small
\setlength{\tabcolsep}{3.5pt}
\renewcommand{\arraystretch}{1.12}

\resizebox{\columnwidth}{!}{
\begin{tabular}{lrrrr}
\toprule

\textbf{Training Configuration}
& $D=10$ & $D=50$ & $D=100$ & $D=200$\\

\midrule

\multicolumn{5}{l}{\textit{Stage 1: Learning from Teacher Experience}}\\

Global Pretraining
& 0.6229
& 0.5020
& \secondscore{0.5103}
& 0.0727\\

+ Dimension-Wise Fine-Tuning
& \bestscore{0.7465}
& \bestscore{0.5370}
& 0.4710
& \bestscore{0.2183}\\

\midrule

\multicolumn{5}{l}{\textit{Stage 2: Performance-Driven Policy Refinement}}\\

\oursrow
+ Policy Refinement (UniCMO)
& \secondscore{0.7461}
& \secondscore{0.5301}
& \bestscore{0.5133}
& \secondscore{0.2177}\\

\bottomrule
\end{tabular}}
\end{table}

\paragraph{Search-Budget Analysis.}
UniCMO obtains higher HV ratios with larger evaluation budgets, particularly at $D=100$ (Figure~\ref{fig:search_budget} in Appendix~\ref{app:rq3_analysis}), indicating that the learned optimizer can benefit from additional search evaluations.

\finding{3}
{Structured search modeling contributes to effective population evolution}
{Constraint information, historical context, population interactions, and evolutionary priors contribute to optimization performance, with the evolutionary prior yielding the largest HV difference in the evaluated ablations.}

\subsection{Training Effectiveness (RQ4)}

We investigate the effectiveness of the two-stage training framework by comparing the optimization performance after global pretraining, dimension-wise fine-tuning, and performance-driven policy refinement.

As shown in Table~\ref{tab:training_ablation}, dimension-wise fine-tuning improves HV at $D=10$, $50$, and $200$, with the largest gain at $D=200$ (0.0727 to 0.2183), but reduces HV at $D=100$. Performance-driven policy refinement improves HV at $D=100$ (0.4710 to 0.5133), surpassing global pretraining, while slightly reducing HV at the other dimensionalities. Overall, the complete model outperforms global pretraining across all four dimensionalities, demonstrating the complementary but dimension-dependent effects of the subsequent training steps.

\finding{4}
{Training strategies provide complementary, dimension-dependent benefits}
{Dimension-wise fine-tuning improves optimization performance at several dimensionalities, while performance-driven policy refinement can compensate for performance degradation introduced during fine-tuning.}

\section{Conclusion}

In this work, we propose UniCMO, a unified pretrained optimizer for diverse constrained multi-objective optimization problems across different decision-space dimensionalities. UniCMO formulates the distillation of search knowledge from evolutionary algorithms with complementary strengths as conditional population generation. It learns dimension-general, constraint-aware search representations to model Pareto-related population interactions and historical search dynamics, exploits problem-specific population structures for candidate generation, and employs two-stage training to acquire and refine search strategies. Extensive experiments demonstrate the generalization and dimensional scalability of UniCMO, showing that selective learning from complementary teacher experience can yield optimization capabilities beyond those of individual teachers, while revealing the dimension-dependent effectiveness of training strategies. This work takes a step toward algorithm modelization, opening new research directions in large-scale optimization pretraining and self-evolving optimization models.

\bibliography{example_paper}
\bibliographystyle{icml2027}


\appendix

\section{Additional Details of UniCMO}

This section supplements the search state encoder and population-conditioned search decoder in Section~\ref{sec:method} and presents the closed-loop optimization procedure.

\subsection{Constraint-Aware Search State Representation}
\label{app:encoder}

\paragraph{Dimension-General Feature Construction.}
For each optimization problem, we estimate the normalization statistics exclusively from the initial evaluated population $P_0$. For a scalar feature $a$ (a decision coordinate, an objective, or a constraint), let $\mathbf{a}_0\in\mathbb{R}^{N}$ contain its values in $P_0$. Its center $\mu_a$ and scale $s_a$ are computed as
\begin{equation}
\begin{aligned}
\mu_a
&=\operatorname{median}(\mathbf{a}_0),\\
q_a
&=\frac{Q_{0.75}(\mathbf{a}_0)-Q_{0.25}(\mathbf{a}_0)}
{1.349},\\
s_a
&=\begin{cases}
q_a, & q_a>10^{-10},\\
\max(\operatorname{Std}(\mathbf{a}_0),10^{-6}),
& \text{otherwise}.
\end{cases}
\end{aligned}
\label{eq:app_normalizer}
\end{equation}
Here, $Q_p$ is the empirical $p$-quantile and $\operatorname{Std}$ is the population standard deviation. The normalization statistics are fixed throughout an optimization run. The normalized feature value is
$\bar a=\operatorname{clip}_{[-b,b]}((a-\mu_a)/s_a)$,
where $b=8$ for decision variables and $b=10$ for objectives and constraints. The operator $\operatorname{clip}_{[a,b]}$ denotes element-wise clipping to the specified interval.

To retain coordinate-specific information under dimension-shared encoding, each scalar feature is augmented with its relative dimensional position. For a feature vector of length $n$, we use $p_{j,n}=(j-1)/(n-1)$ for $n>1$ and $p_{1,1}=0$. The relative position embedding is defined as
$\mathbf{p}_{j,n}=[\sin(2\pi p_{j,n});\cos(2\pi p_{j,n})]$.

\paragraph{Constraint-Aware Individual Representation.}
Using the normalized values and relative position embeddings, we construct separate coordinate-level features for decision variables, objectives, and constraints:
\begin{equation}
\begin{aligned}
\mathbf{a}^{x}_{\ell,i,d}
&=[\bar{x}_{\ell,i,d};\mathbf{p}_{d,D}],\\
\mathbf{a}^{f}_{\ell,i,m}
&=[\bar{f}_{\ell,i,m};\mathbf{p}_{m,M}],\\
\mathbf{a}^{g}_{\ell,i,c}
&=[\bar{g}_{\ell,i,c};
\max(0,\bar{g}_{\ell,i,c});
\mathbf{p}_{c,C}],
\end{aligned}
\end{equation}
where $d$, $m$, and $c$ index decision variables, objectives, and unified constraints, respectively. The bar denotes the normalization described above.

Each feature type is processed by a separate multilayer perceptron (MLP), with parameters shared along its corresponding dimension axis. Each MLP produces 128 features per coordinate. Mean and max pooling yield fixed-dimensional embeddings for decision, objective, and constraint information, each with 256 features. The constraint embedding is set to zero when $C=0$.

To explicitly preserve constraint satisfaction information, the constraint violation in Eq.~\eqref{eq:cv} is computed from the original constraint values rather than their centered and scaled counterparts. The logarithmic constraint violation and its feasibility indicator, with a numerical threshold of $10^{-12}$, are concatenated with the three feature embeddings. The resulting 770-dimensional representation is projected into a 128-dimensional individual embedding through Eq.~\eqref{eq:individual_representation}.

\paragraph{Population Relational Encoding.}
The population encoder operates on the individual embedding matrix $\mathbf{H}_\ell$ defined in Section~\ref{sec:encoder}. Since each individual embedding incorporates both objective and constraint information, self-attention provides a mechanism for implicitly modeling interactions associated with constraint satisfaction, Pareto trade-offs, and population distributions.

The population encoder does not require a predefined Pareto ranking or an explicitly constructed constraint-dominance matrix as input. Instead, its relational representations are learned jointly with the candidate generation strategy through the training objective in Section~\ref{sec:training}.

The contextualized individual features are aggregated using mean and max pooling, followed by the projection $\psi_{\mathrm{pop}}$, to obtain the population embedding $\mathbf{s}_\ell$ in Eq.~\eqref{eq:population_temporal}. This embedding summarizes population-level information for subsequent temporal modeling, while the individual embeddings are retained for adaptive population grouping.

\paragraph{Temporal Search Dynamics.}
The search trend vector $\mathbf{r}_\ell$ in Eq.~\eqref{eq:search_context} characterizes changes in constraint satisfaction, objective quality, and population distributions between observed search states. For an evaluated population $P=(\mathbf{X},\mathbf{F},\mathbf{G})$, we compute the following statistics:
\begin{equation}
\begin{aligned}
FR(P)
&=\frac{1}{N}\sum_{i=1}^{N}
\mathbb{I}[CV(\mathbf{x}_i)\leq10^{-12}],\\
\eta(P)
&=\log\left(
1+\frac{1}{N}\sum_{i=1}^{N}CV(\mathbf{x}_i)
\right),\\
S_x(P)
&=\frac{1}{D}\sum_{d=1}^{D}
\operatorname{Std}_i(X_{i,d}),\\
S_f(P)
&=\frac{1}{M}\sum_{m=1}^{M}
\operatorname{Std}_i(F_{i,m}).
\end{aligned}
\label{eq:app_trend_stats}
\end{equation}
Here, $FR$ denotes the feasible solution ratio, $\eta$ summarizes constraint violation, and $S_x$ and $S_f$ measure population spread in the decision and objective spaces, respectively.

For any statistic $z\in\{FR,\eta,S_x,S_f\}$, its previous and current values $z^-$ and $z^+$ are encoded as
\begin{equation}
\begin{aligned}
\mathbf{b}(z^-,z^+)=\big[
&z^-;z^+;z^+-z^-;\\
&(z^-+z^+)/2;|z^+-z^-|/2
\big].
\end{aligned}
\end{equation}
These four encodings contribute 20 features.

To characterize changes in objective quality, let $F^-_{i,m}$ and $F^+_{i,m}$ denote the raw objective values before and after the observed transition, and let
$s_m^-=\max(\operatorname{Std}_i(F^-_{i,m}),10^{-8})$.
The best and mean objective improvements are
\begin{equation}
\begin{aligned}
\Delta_{\mathrm{best}}
&=\frac{1}{M}\sum_{m=1}^{M}
\frac{\min_i F^-_{i,m}-\min_i F^+_{i,m}}
{s_m^-},\\
\Delta_{\mathrm{mean}}
&=\frac{1}{M}\sum_{m=1}^{M}
\frac{\operatorname{Mean}_i F^-_{i,m}
-\operatorname{Mean}_i F^+_{i,m}}
{s_m^-}.
\end{aligned}
\end{equation}

Concatenating the 20 endpoint features, the two objective improvement measures, the evaluation-step fraction $N/B$, and the generation-step fraction $1/\max(1,B/N-1)$ yields the 24-dimensional search trend vector. The same endpoint definition is used for compressed teacher transitions and model-generated transitions. In particular, the last two features describe one student population update even when a teacher transition spans several generations.

The history window contains $L=5$ populations and is left-padded with the earliest available population when necessary. The first trend token and the padding trend tokens are initialized to zero.

The trend vector is projected through
$\mathbf{u}_\ell=\psi_{\mathrm{trend}}(\mathbf{r}_\ell)$
and combined with the corresponding population embedding $\mathbf{s}_\ell$ as specified in Eq.~\eqref{eq:population_temporal}. The temporal encoder operates on the resulting sequence and uses its last output to summarize historical search information.

The dimension embedding $\mathbf{d}_t$ in Eq.~\eqref{eq:population_temporal} is obtained by projecting an 11-dimensional problem descriptor. Let $a_D=\log(1+D)$. The descriptor concatenates $a_D$, $\log(1+M)$, $\log(1+C)$, and eight Fourier features
$[\sin(wa_D);\cos(wa_D)]$
for $w\in\{1,2,4,8\}$. Both the dimension descriptor and the 24-dimensional trend vector are projected into the same hidden space as the population embeddings. The projection $\psi_{\mathrm{ctx}}$ integrates the temporal output, current trend embedding, and dimension embedding into the global search context.

Both the population and temporal encoders consist of two encoder blocks with multi-head self-attention, residual connections, pre-layer normalization, and a position-wise feed-forward network with GELU activation. Each block uses four attention heads, a feed-forward width of 512, and zero dropout. The complete base model configuration is summarized in Table~\ref{tab:app_model_config}.

\subsection{Population-Conditioned Search Decoder}
\label{app:decoder}

\paragraph{Adaptive Population Grouping.}
To implement the soft assignments in Eq.~\eqref{eq:adaptive_grouping}, we apply balanced normalization to the routing logits. The routing network produces logits $\mathbf{R}_t\in\mathbb{R}^{N\times K}$, with $K=4$. Starting from a positive matrix $\mathbf{W}$ obtained by exponentiating and normalizing the routing logits, we alternate row and column normalization:
\begin{equation}
W_{i,k}\leftarrow\frac{W_{i,k}}{\sum_{j=1}^{K}W_{i,j}},\qquad
W_{i,k}\leftarrow\frac{W_{i,k}}{K\sum_{j=1}^{N}W_{j,k}}.
\end{equation}
A final row normalization yields $A_{t,i,k}=W_{i,k}/\sum_j W_{i,j}$. This encourages balanced group utilization while preserving soft individual assignments without predefined group roles.

\paragraph{Learnable Evolutionary Prior.}
Given the group representations $\mathbf{h}_{t,k}$, global context $\mathbf{c}_t$, and soft assignments $\mathbf{A}_t$, the group-level parameters and their individual-level combinations are
\begin{equation}
\begin{aligned}
\alpha_{t,k}^{\mathrm{grp}}
&=\psi_\alpha([\mathbf{h}_{t,k};\mathbf{c}_t]),\quad \beta_{t,k}^{\mathrm{grp}}=\psi_\beta([\mathbf{h}_{t,k};\mathbf{c}_t]),\\
\alpha_{t,i}
&=\sum_{k=1}^{K}A_{t,i,k}\alpha_{t,k}^{\mathrm{grp}},\quad \beta_{t,i}=\sum_{k=1}^{K}A_{t,i,k}\beta_{t,k}^{\mathrm{grp}},
\end{aligned}
\label{eq:evolutionary_parameters}
\end{equation}
The bounded parameter predictors in Eq.~\eqref{eq:evolutionary_parameters} are implemented as $\psi_\alpha(\cdot)=0.30+0.60\operatorname{sigmoid}(f_\alpha(\cdot))$ and $\psi_\beta(\cdot)=0.10+0.85\operatorname{sigmoid}(f_\beta(\cdot))$, where $f_\alpha$ and $f_\beta$ are scalar-output MLPs. For the binomial crossover in Eq.~\eqref{eq:evolutionary_prior}, we independently sample uniform random numbers for each decision coordinate and compare them with $\beta_{t,i}$. One uniformly selected coordinate per individual is forced to participate in crossover. The forward pass uses the resulting binary mask $\mathbf{m}_{t,i}^{\mathrm{hard}}$, while the backward pass uses the straight-through surrogate
\begin{equation}
\mathbf{m}_{t,i}=\mathbf{m}_{t,i}^{\mathrm{hard}}+
\left(\beta_{t,i}-\operatorname{sg}(\beta_{t,i})\right)\mathbf{1}_D,
\end{equation}
where $\operatorname{sg}$ denotes stop-gradient and $\mathbf{1}_D$ is the $D$-dimensional all-ones vector. This preserves the discrete forward operation while providing a gradient surrogate for the crossover controller. The donor indices are sampled without replacement from the other population members and are not differentiated. The prior candidates are clipped to $[-8,8]$ in the normalized decision space.

\paragraph{Group-Conditioned Search Transport.}
The velocity field in Eq.~\eqref{eq:conditional_transport} uses a shared network $\phi_v$ to predict the scalar velocity of each decision coordinate:
\begin{equation}
\begin{aligned}
[v_\theta(\mathbf{U},\tau\mid\mathbf{c}_t,\bar{\mathbf{H}}_t)]_{i,d}
&\!=\phi_v(\mathbf{a}_{i,d}(\tau)),\\
\mathbf{a}_{i,d}(\tau)&=[U_{i,d};\mathbf{p}_{d,D};\mathbf{q}(\tau);\mathbf{c}_t;\bar{\mathbf{h}}_{t,i}],\\
\mathbf{q}(\tau)&=[\sin(w\tau);\cos(w\tau)]_{w\in\{1,2,4,8\}}.
\end{aligned}
\end{equation}
Here $\mathbf{a}_{i,d}(\tau)$ is the coordinate-level conditioning vector, $\mathbf{U}$ is the candidate matrix at transport time $\tau$, and $\mathbf{q}(\tau)$ is the eight-dimensional time embedding. The shared network consists of an input projection, two residual blocks, and a scalar output projection. Each residual block applies layer normalization, a twofold linear expansion, GELU, and a projection back to the hidden width, with residual scaling of $0.5$.

We integrate the conditional velocity field in Eq.~\eqref{eq:conditional_transport} from $\tau=0$ to $1$ using the second-order Heun method with four steps. The resulting candidates are clipped to $[-8,8]$, transformed back to the original decision space, and clipped to the problem bounds. No additional objective or constraint evaluations are required during integration.

\subsection{Closed-Loop Optimization}

\paragraph{Auxiliary Candidate Generation.}
Each generation evaluates 80 model-generated candidates and 20 auxiliary candidates, split equally between global DE and archive DE. Global DE samples donor vectors from the current population, while archive DE replaces one differential donor with an archived vector. Both use a scaling factor of 0.5 and a crossover probability of 0.7, with donor sampling with replacement and at least one forced crossover coordinate. The archive prioritizes feasible solutions and otherwise retains low-CV solutions. It is periodically updated from evaluated parents, offspring, and previous archive entries without additional function evaluations.

\paragraph{Environmental Selection and Evaluation Budget.}
Environmental selection applies constraint dominance to the union of parents and offspring. Feasible solutions are selected by non-dominated sorting and crowding distance, and remaining slots are filled by infeasible solutions in ascending order of CV. Algorithm~\ref{alg:app_inference} summarizes the procedure. The initial population and each subsequent update consume $N$ evaluations.

\begin{algorithm}[tb]
\caption{Optimization with UniCMO}
\label{alg:app_inference}
\begin{algorithmic}[1]
\STATE \textbf{Input:} Trained generator $\pi_\theta$, black-box evaluator, bounds $\Omega$, budget $B$
\STATE Initialize and evaluate $P_0$ with $N=100$ uniformly sampled solutions
\STATE Fit normalization statistics from $P_0$ and initialize the history and archive
\STATE $b\leftarrow N$, $t\leftarrow0$
\WHILE{$b<B$}
    \STATE Construct $\mathcal{H}_t$ and generate $\widetilde{\mathbf{X}}_t$ using Eq.~\eqref{eq:framework}
    \STATE Generate ten global-DE and ten archive-DE candidates
    \STATE Combine these with the first 80 model-generated candidates
    \STATE Evaluate the $N$ new candidates to obtain offspring $O_t$
    \STATE Select $P_{t+1}$ from $P_t\cup O_t$ by constraint dominance
    \STATE Refresh the evaluated archive when scheduled
    \STATE Update the search history; $b\leftarrow b+N$; $t\leftarrow t+1$
\ENDWHILE
\STATE \textbf{Output:} Evaluated population sequence $(P_0,\ldots,P_t)$
\end{algorithmic}
\end{algorithm}

\section{Training Details of UniCMO}

This section supplements the two-stage training framework in Section~\ref{sec:training}.

\subsection{Stage 1: Global Pretraining}
\label{app:teacher_learning}

Global pretraining uses the teacher corpus constructed through family-wise teacher selection in Section~\ref{sec:experimental_setup}.

\paragraph{Optimal Transport Matching.}
Let $\mathbf{Y}\in\mathbb{R}^{N\times D}$ be the normalized decision matrix of the teacher target population and let $\mathfrak{S}_N$ be the set of permutations of its individual indices. To align the unordered source and target populations, we compute
\begin{equation}
\sigma^*
=
\arg\min_{\sigma\in\mathfrak{S}_N}
\sum_{i=1}^{N}
\|\mathbf{z}_{t,i}-\mathbf{Y}_{\sigma(i)}\|_2^2.
\label{eq:optimal_matching}
\end{equation}
We solve this assignment using the Hungarian algorithm. Reordering $\mathbf{Y}$ by $\sigma^*$ yields $\mathbf{Y}^*$ in Eq.~\eqref{eq:cfm_loss}. The assignment is computed on detached samples, while gradients propagate through the source prior and velocity prediction.

\paragraph{Population Quality and Key-State Selection.}
For a population $P$, let $FR(P)$ denote its feasible solution ratio, $V(P)$ a dominated-volume proxy for feasible solutions, $I(P)$ a normalized objective convergence measure, and $\nu(P)=N^{-1}\sum_{i=1}^{N}\log(1+CV(\mathbf{x}_i))$ the mean logarithmic constraint violation. Let $\nu_0=\nu(P_0^{\mathrm{T}})$ denote the initial teacher value. Define
\begin{equation}
q_{\mathrm{cv}}(P)=\operatorname{clip}_{[-2,2]}\left(
\frac{\nu_0-\nu(P)}{\max(1,|\nu_0|)}\right).
\end{equation}
For populations containing feasible individuals, define
\begin{equation}
q_{\mathrm{f}}(P)=1+0.3FR(P)+0.5V(P)+0.2I(P).
\end{equation}
The population quality function is
\begin{equation}
Q(P)=\begin{cases}
q_{\mathrm{cv}}(P), & FR(P)=0,\\
q_{\mathrm{f}}(P), & FR(P)>0.
\end{cases}
\label{eq:population_quality}
\end{equation}
To compare populations without requiring the true CPF, we compute $V(P)$ and $I(P)$ using a common reference range within each teacher trajectory. Let $\bar{F}^{\mathrm{T}}_{t,i,m}$ denote the teacher objective values after initial-population normalization. We define the lower and upper reference bounds for objective $m$ as
\begin{equation}
\begin{aligned}
a_m&=\min_{t,i}\bar{F}^{\mathrm{T}}_{t,i,m},\\
b_m&=\max_{t,i}\bar{F}^{\mathrm{T}}_{t,i,m},\\
b_m^+&=b_m+0.1\max(b_m-a_m,10^{-6}).
\end{aligned}
\end{equation}
The objective value used for computing quality is $\widetilde{f}_{t,i,m}=\operatorname{clip}_{[0,1]}((\bar{F}^{\mathrm{T}}_{t,i,m}-a_m)/\max(b_m^+-a_m,10^{-8}))$. Let $\mathcal{I}_f(P)$ be the indices of feasible individuals under the numerical criterion in Eq.~\eqref{eq:app_trend_stats}. For populations containing feasible solutions, the dominated-volume and convergence terms are
\begin{equation}
\begin{aligned}
V(P)&=\frac{1}{S}\sum_{j=1}^{S}\mathbb{I}\big[\exists i\in\mathcal{I}_f(P):\qquad \widetilde{f}_{i,m}\leq w_{j,m},\ \forall m\big],\\
I(P)&=1-\min_{i\in\mathcal{I}_f(P)}\frac{1}{M}\sum_{m=1}^{M}\widetilde{f}_{i,m},
\end{aligned}
\end{equation}
where $S=64$ and $\mathbf{w}_j\in[0,1]^M$ are fixed uniformly sampled reference points. Both terms are zero when no feasible individual is present. The trajectory-wide reference statistics and quality measures are used exclusively for offline supervision.

Starting from the initial teacher population, we recursively select key states according to Eq.~\eqref{eq:keyframe_selection}, retaining the highest-quality and final states of the trajectory. This yields a compressed sequence $\mathcal{K}_H=(k_0=0,k_1,\ldots,k_J=T)$, where $J$ is the number of retained transitions. Each training example uses the latest $L$ retained states as its history and the subsequent state as its target, with trends recomputed between retained states. Pretraining begins with adjacent transitions ($H=1$) and progressively increases the lookahead span while retaining the CFM objective in Eq.~\eqref{eq:cfm_loss}.

\begin{table}[t]
\centering
\caption{Benchmark partition. Counts refer to distinct problem templates rather than individual optimization runs.}
\label{tab:benchmark_partition}

\small
\setlength{\tabcolsep}{2pt}
\renewcommand{\arraystretch}{0.7}

\begin{tabular}{lrrrr}
\toprule

\textbf{Problem Family}
& \textbf{Train}
& \textbf{Val.}
& \textbf{Same-Family Test}
& \textbf{OOD Test}\\

\midrule

CF       & 7  & 1 & -- & -- \\
DAS-CMOP & 7  & 1 & -- & -- \\
MW       & 10 & 2 & 2  & -- \\
NCTP     & 18 & 2 & 5  & -- \\
ZXH-CF   & 14 & 2 & 4  & -- \\

\midrule

C-DTLZ   & -- & -- & -- & 10 \\
LIR-CMOP & -- & -- & -- & 14 \\
SDC      & -- & -- & -- & 15 \\

\midrule

\textbf{Total}
& \textbf{56}
& \textbf{8}
& \textbf{11}
& \textbf{39}\\

\bottomrule
\end{tabular}
\end{table}

\subsection{Stage 1: Dimension-Wise Fine-Tuning}
\label{app:dimension_adaptation}

Starting from the globally pretrained model, dimension-wise fine-tuning groups existing teacher trajectories by decision-space dimensionality and learns low-rank parameter updates using LoRA~\citep{hu2022lora}, retaining the objective in Eq.~\eqref{eq:cfm_loss}.

\subsection{Stage 2: Performance-Driven Policy Refinement}
\label{app:policy_refinement}

Starting from the model trained in Stage 1, we generate stochastic search branches on synthetic CMOPs derived from the training problems. Branches share an evaluated search context and evaluation budget but use different search randomness. Each branch executes successive population updates before its outcome is assessed.
When no feasible solution is found, branch performance is measured by constraint-violation reduction. Otherwise, it is measured by the local hypervolume of feasible non-dominated solutions under a shared reference scale. Relative branch outcomes provide learning signals for policy-gradient updates with KL regularization relative to a fixed reference policy. Training and model selection use separate synthetic task sets. The refinement configuration is listed in Table~\ref{tab:app_rl_config}.

\section{Experimental Configuration}
\label{app:implementation}

\subsection{Additional Evaluation Details}

Table~\ref{tab:benchmark_partition} summarizes the benchmark partition. All same-family experiments use the same test set. At each evaluation prefix, we report the best single-generation population.

\subsection{Model and Training Hyperparameters}

Table~\ref{tab:app_model_config} reports the base architecture, which contains 1,750,279 parameters before adaptation. Coordinate-shared networks allow the decision, objective, and constraint axes to vary without changing the learned projection matrices.

\begin{table}[tb]
\centering
\caption{Default base model configuration.}
\label{tab:app_model_config}
\small
\begin{tabular}{lr}
\toprule
Setting & Value \\
\midrule
Population size $N$ & 100 \\
History length $L$ & 5 \\
Latent search groups $K$ & 4 \\
Representation width & 128 \\
Scalar feature-network width & 64 \\
Population encoder blocks & 2 \\
Temporal encoder blocks & 2 \\
Attention heads & 4 \\
Encoder feed-forward width & 512 \\
Flow hidden width & 192 \\
Flow residual blocks & 2 \\
Heun integration steps & 4 \\
Base model parameters & 1,750,279 \\
\bottomrule
\end{tabular}
\end{table}

\begin{table}[tb]
\centering
\caption{Global pretraining hyperparameters.}
\label{tab:app_pretrain_config}
\small
\begin{tabular}{lr}
\toprule
Setting & Value \\
\midrule
Optimizer & Adam \\
Peak learning rate & $3\times10^{-4}$ \\
Minimum learning rate & $10^{-5}$ \\
Effective batch size & 128 \\
\bottomrule
\end{tabular}
\end{table}

\begin{figure*}[t]
    \centering
    \includegraphics[width=0.95\textwidth]
    {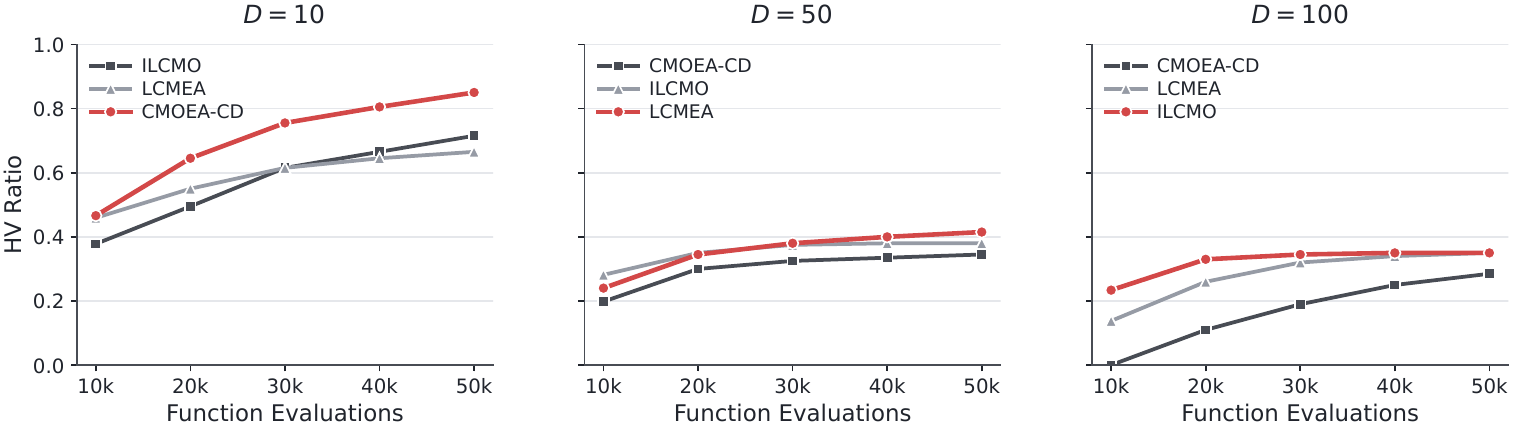}
    \caption{Teacher search performance at $D\in\{10,50,100\}$ across evaluation budgets.}
    \label{fig:teacher_heterogeneity}
\end{figure*}

\begin{figure*}[t]
    \centering
    \includegraphics[width=0.95\textwidth]
    {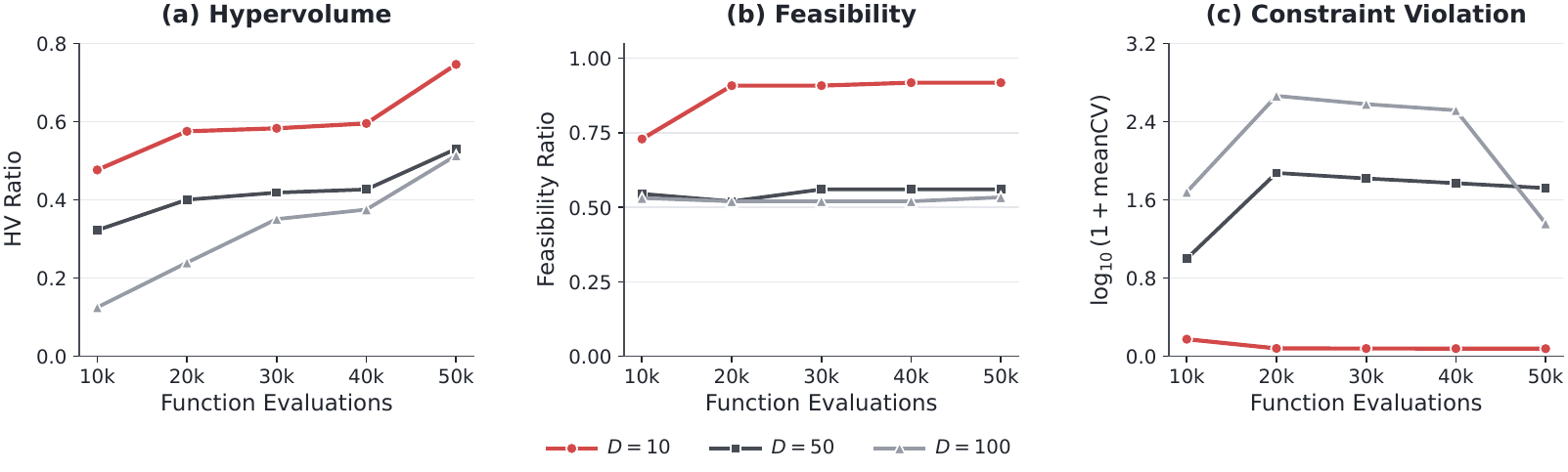}
    \caption{Performance of UniCMO across evaluation budgets. (a) HV ratio. (b) Feasibility ratio. (c) Mean constraint violation expressed as $\log_{10}(1+\mathrm{meanCV})$.}
    \label{fig:search_budget}
\end{figure*}
\begin{table}[t]
\centering
\vspace{-0.2cm}
\caption{Multi-branch policy-refinement hyperparameters.}
\label{tab:app_rl_config}
\small
\begin{tabular}{lr}
\toprule
Setting & Value \\
\midrule
Branches per segment & 8 \\
Population updates per branch & 10 \\
Learning rate & $3\times10^{-7}$ \\
Reference KL coefficient & 0.03 \\
\bottomrule
\end{tabular}
\vspace{-0.2cm}
\end{table}

We train the global model end-to-end using Adam, with linear warmup followed by cosine learning-rate decay. Tables~\ref{tab:app_pretrain_config} and~\ref{tab:app_rl_config} report the pretraining and policy-refinement hyperparameters, respectively.

\section{Supplementary Experimental Analyses}
\label{app:additional_analyses}

\subsection{Teacher Knowledge Acquisition (RQ2)}
\label{app:rq2_analysis}

\begin{figure}[t]
    \centering
    \vspace{-0.3cm}
    \includegraphics[width=0.7\columnwidth]{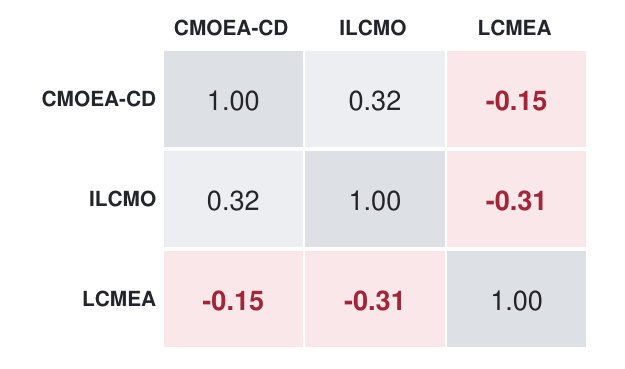}
    \caption{Mean pairwise gradient cosine similarities among teachers during global pretraining. Positive and negative values indicate aligned and opposing gradient directions, respectively.}
    \vspace{-0.2cm}
    \label{fig:rq2_gradient_conflict}
\end{figure}

\paragraph{Heterogeneous Teacher Search Behaviors.}
Figure~\ref{fig:teacher_heterogeneity} compares the search dynamics of CMOEA-CD, ILCMO, and LCMEA at $D\in\{10,50,100\}$. At $D=10$, CMOEA-CD consistently achieves the highest HV ratios. At $D=50$, ILCMO performs better initially, while LCMEA achieves higher HV ratios at larger evaluation budgets. At $D=100$, ILCMO performs well throughout the search, while LCMEA gradually approaches its performance. The relative strengths of the teachers therefore depend on both dimensionality and search progress.
\paragraph{Gradient Alignment among Teachers.}
We compute pairwise cosine similarities between teacher gradients during global pretraining and average the similarities for each teacher pair. Figure~\ref{fig:rq2_gradient_conflict} shows positive mean similarity between CMOEA-CD and ILCMO, but negative mean similarities for both pairs involving LCMEA. These results suggest potential interference among teacher-specific learning signals in a shared model, consistent with the performance of all-teacher mixing in RQ2.
\subsection{Architectural Effectiveness (RQ3)}
\label{app:rq3_analysis}

\paragraph{Performance across Function Evaluation Budgets.}
We evaluate UniCMO under evaluation budgets ranging from 10,000 to 50,000 FEs.
As shown in Figure~\ref{fig:search_budget}, HV ratios increase across all evaluated dimensionalities, with the largest improvement at $D=100$. Feasibility-related metrics exhibit different search dynamics across dimensionalities. These results demonstrate that UniCMO can further improve CPF approximation with additional search evaluations.

\end{document}